\documentclass{article}

\usepackage[preprint]{corl_2024} %

\usepackage{mathtools}
\usepackage{amsfonts}
\usepackage{graphics}
\usepackage[pdftex]{graphicx}
\usepackage{wrapfig}
\usepackage{color}
\usepackage{dsfont}
\usepackage{xparse}
\usepackage{algorithmicx}
\usepackage[ruled]{algorithm}
\usepackage{algpseudocode}
\usepackage{amssymb}
\usepackage{hyperref}
\usepackage{amsmath,amsfonts,bm}
\usepackage{bbm}
\usepackage{booktabs}
\usepackage{float}
\title{BENI Parkour: Depth-Based Obstacle Crossing for a Wheel-Legged Robot}

\author{
Xuerui Wang \\
Cornell University \\
\texttt{xw773@cornell.edu} \\
\And
Bingyixuan Dong \\
Cornell University \\
\texttt{bd483@cornell.edu} \\
}

\begin{document}
\maketitle

\begin{abstract}
Parkour requires a robot to perceive each obstacle ahead and to select the right skill at the right time. We study
this problem on BENI, a small wheel-legged robot that crosses simulated lanes of four to six mixed obstacles from an
$80\times60$ depth image and its body state. Two low-level skills stay frozen, the OpenBeni jump policy and a crawl
policy that we fine-tune from it, and a high-level controller decides how fast to drive, how low to carry the body,
and when to jump. We build this controller in two ways. A recurrent RL policy, trained with PPO through a
single-obstacle curriculum and then on mixed lanes, reaches the goal in 78\% of the episodes on its training lanes
and in 68\% on held-out lanes. A prompted language model with the same observation and no training, Claude
Opus~5.5, reaches the goal in 22 of 32 identical held-out episodes against 21 for the RL policy; however, the two
fail in different places, the LLM controller runs about 12 times slower than real time, and smaller models fail on
most lanes.
\end{abstract}

\section{Introduction}

Parkour is a grand challenge for robot locomotion: the robot has to perceive each obstacle ahead and to select the
right skill at the right time. Recent quadrupedal systems jump gaps, climb boxes, and crawl under barriers from
depth images~\citep{zhuang2023parkour,cheng2024extreme,hoeller2024anymal}. We study the same problem on BENI, a
small wheel-legged robot from the OpenBeni project~\citep{openbeni} that drives fast on its wheels, similar to
Ascento~\citep{klemm2019ascento}, and jumps and crouches with its legs. BENI has to cross a simulated lane of four to
six mixed obstacles including pits, boxes, bars, tunnels, and ramps, and to stop at a goal behind the last one, while
it observes only an $80\times60$ depth image and its own body state and receives no map of the lane.

\begin{figure*}[h]
\centering
\includegraphics[width=0.85\linewidth]{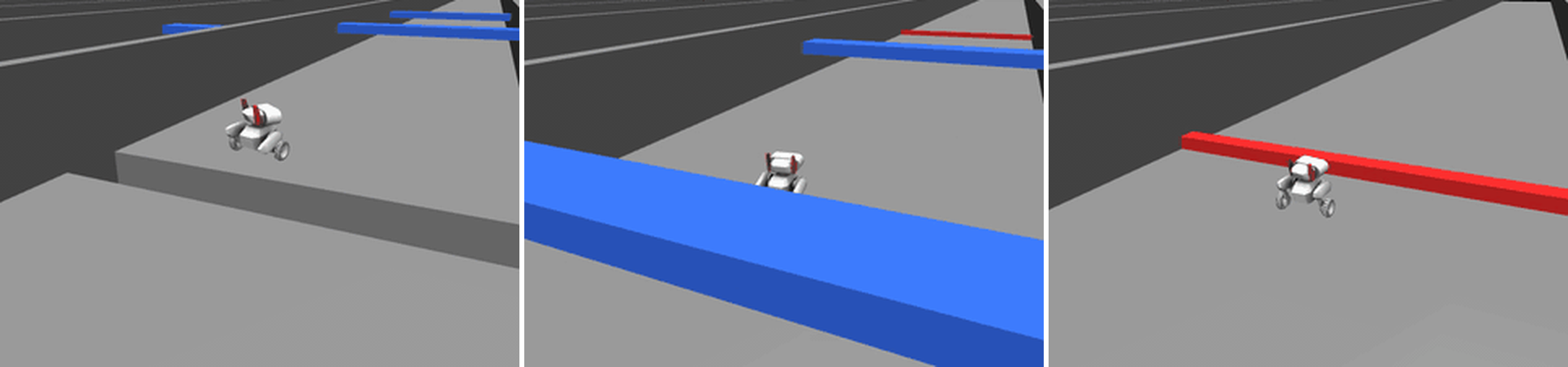}
\caption{\textbf{BENI crosses a test lane from depth alone.} The RL controller jumps a pit (left), crouches
under a tunnel (middle), and jumps a bar (right) on a lane it never trained on.}
\label{fig:teaser}
\end{figure*}

We split the problem into two levels. At the bottom are two frozen 100\,Hz policies: the jump policy released with
OpenBeni and our crawl policy, a fine-tuned copy of it that drives with the body lowered to 0.067\,m. We keep both
because a single policy does not hold both skills: while the crawl policy learned to crouch, its jump landing rate
fell from 95\% to 25\%. On top, a high-level controller only sends a forward speed, a body height, and a jump
trigger, so that the difficulty lies in this decision (Figure~\ref{fig:teaser}): a pit, a box, or a bar requires a
jump that starts at the right distance, a tunnel requires a crouch, and a ramp requires steady driving. We build
this controller in two ways: an RL policy trained with PPO~\citep{schulman2017ppo}, first on single obstacles of
growing size (env1) and then on mixed lanes (env2), and a prompted language model without training. We compare the two on lanes that neither has seen.

\paragraph{What We Build On and What We Contribute.}
We build on the OpenBeni robot model and its jump policy~\citep{openbeni}, on mjlab and MuJoCo for
simulation~\citep{zakka2026mjlab,todorov2012mujoco}, on RSL-RL for PPO~\citep{schwarke2025rslrl}, on the frozen
DeFM depth encoder~\citep{patel2026defm}, and on language models accessed through their APIs.

Our contributions are (i)~a low-level skill layer for all five obstacle kinds, i.e., our crawl policy and a skill interface that switches between the two skills and fixes the take-off time of a jump; (ii)~the parkour environments
env1 and env2 with a held-out test layout; (iii)~the RL controller with its observation, action, and reward design
and its two-stage training; (iv)~the LLM controller with its call schedule, depth table, and instructions; and
(v)~an evaluation of both controllers on identical episodes, together with a browser port of the RL controller.

\section{Related Work}

\paragraph{Vision-Based Parkour.}
Legged robots cross parkour courses with policies that map depth and proprioception to joint targets:
\citet{agarwal2022egocentric} traverse stairs and gaps from an egocentric depth camera, Robot Parkour
Learning~\citep{zhuang2023parkour} distills climbing, leaping, and crawling skills into a single depth policy,
Extreme Parkour~\citep{cheng2024extreme} extends this line of work to longer jumps, and ANYmal
Parkour~\citep{hoeller2024anymal} combines separate locomotion skills with a high-level policy that selects among
them. These methods train the joint-level skills themselves, which requires a large amount of simulated experience.
In contrast, we keep the skills frozen and study only the high-level decision of which skill to use and when.

\paragraph{Wheel-Legged Robots.}
Ascento~\citep{klemm2019ascento} shows that a two-wheeled robot with legs drives efficiently and jumps onto steps,
and OpenBeni~\citep{openbeni} releases a simulation model of such a robot with learned policies that drive, jump,
and get up after a fall. Neither decides from a camera when to jump, whereas both of our controllers do.

\paragraph{Curricula and Generalization in RL.}
Terrain curricula, in which each simulated robot moves to harder terrain as it succeeds, make legged locomotion
trainable within minutes~\citep{rudin2022learning}, whereas RL agents overfit a fixed set of training
levels~\citep{cobbe2019quantifying}. Our RL controller therefore combines a per-environment curriculum with a
held-out layout of lanes, and we report the success rates on training and held-out lanes separately.

\paragraph{Language Models over Robot Skills.}
Language models have been used to choose among pretrained robot skills~\citep{ahn2022saycan}, to write the programs
that call them~\citep{liang2023code}, and, for legged robots, to generate foot contact patterns~\citep{tang2023saytap}
or to design rewards~\citep{yu2023language}. In most of these systems, the model decides at the time scale of a
task, and the timing within a skill is left to the low-level controller. In contrast, our LLM controller sits inside
the control loop: it is called four times per simulated second and must place a jump trigger within a window of
about 0.15\,m.

\section{Problem Formulation}

\paragraph{Environment.}
We simulate BENI in mjlab~\citep{zakka2026mjlab}, built on MuJoCo~\citep{todorov2012mujoco}. A lane is a straight track with a wall on each side, along which the robot drives
in the positive $x$ direction. It contains an obstacle sequence $\xi=\{(\kappa_k,x_k,\theta_k)\}_{k=1}^{K}$, where
$\kappa_k\in\{\text{pit},\text{box},\text{bar},\text{tunnel},\text{ramp}\}$ denotes the kind of the $k$-th obstacle,
$x_k$ its position along the lane, and $\theta_k$ its size (Table~\ref{tab:obstacles}). In every episode, the robot
starts at a random position $x_0$ before the first obstacle, and a new goal $x_g$ is drawn 2 to 4\,m past the last
obstacle.

\begin{table}[ht]
\centering
\small
\begin{tabular}{l l l}
\toprule
Obstacle & The robot has to & Size range \\
\midrule
Pit & jump across & width 0.15--0.35\,m, depth 0.25\,m \\
Box & jump onto it and drive off the far end & height 0.06--0.12\,m, length 1\,m \\
Bar & jump over it & height 0.06--0.12\,m, length 0.1\,m \\
Tunnel & crawl under a slab & clearance 0.20--0.26\,m, length 0.3\,m \\
Ramp & drive up to a platform and step down & slope 8--20$^\circ$, platform 0.15\,m high \\
\bottomrule
\end{tabular}
\caption{\textbf{The five obstacle kinds.} Each obstacle spans the full width of the lane.}
\label{tab:obstacles}
\end{table}

\paragraph{Observation and Action.}
The skill interface accepts a command every 0.05\,s, i.e., at 20\,Hz. Both high-level controllers act on the same
partial observation $o_t=(p_t,g_t,d_t)$. Here, $p_t\in\mathbb{R}^{23}$ denotes the proprioception, which consists of
the body angular velocity (3 dimensions), the gravity direction in the body frame (3 dimensions), the joint positions (5 dimensions) and velocities (7 dimensions), the previous speed and height action (2 dimensions), and three jump-status flags; $g_t=\mathrm{clip}(x_g-x_t,\,-1,\,2)$
denotes the remaining distance to the goal (m), which saturates at 2\,m so that the controller observes the goal
only once it is close; and $d_t\in\mathbb{R}^{60\times80}$ is a depth image from the front camera. Neither
controller receives a map of the lane or the true velocity. Each outputs $a_t=(v_t,h_t,j_t)$,
where $v_t\in[0,1.5]$\,m/s is the forward speed, $h_t\in[0.067,0.110]$\,m the base height, and $j_t\in\{0,1\}$ a
jump trigger. Two frozen low-level skills convert $a_t$ into joint targets at 100\,Hz (Section~\ref{sec:skills}).

\paragraph{Success and Failure.}
An episode succeeds when the robot holds a stop at the goal for 0.5\,s, i.e., $|g_t|<0.3$\,m (in env2,
$-1<g_t<0.3$\,m), a planar speed below 0.2\,m/s, a body tilt below $20^\circ$, and no body contact, within the time
budget $T=4+(x_g-x_0)/0.6$\,s, i.e., an average speed of 0.6\,m/s plus 4\,s. It fails when the robot tilts beyond
$60^\circ$ for 0.3\,s, drops into a pit, advances less than 0.1\,m within 3\,s, touches the terrain with its body
for 0.5\,s, drives more than 1\,m past the goal, or exceeds $T$.

\paragraph{Assumptions and Metrics.}
A scripted heading hold keeps the robot along its lane, every obstacle spans the full lane width, the distance to
the goal is known, as odometry would provide, and the low-level skills remain frozen. We report the fraction of
episodes that reach the goal, separately for the training lanes and the held-out test lanes.

\section{Method}
\label{sec:method}

\begin{figure*}[t!]
\centering
\includegraphics[width=0.8\linewidth]{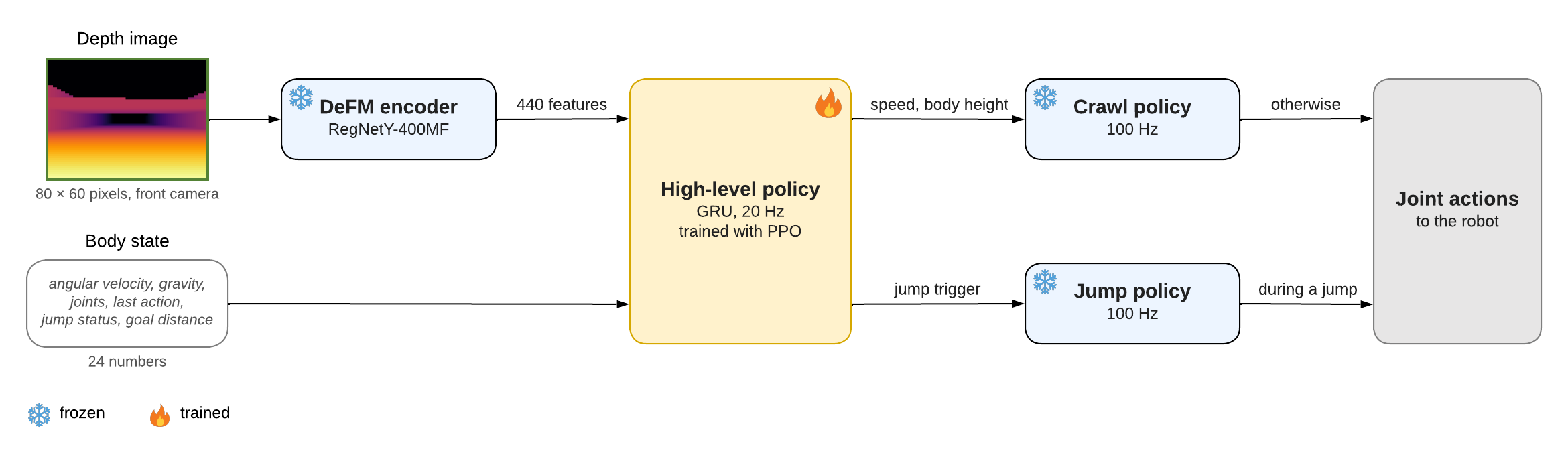}
\caption{\textbf{Method overview with the RL controller.} A high-level policy reads the encoded depth image and the
body state at 20\,Hz and commands two frozen low-level policies, which produce the joint actions at 100\,Hz.}
\label{fig:overview}
\end{figure*}

As shown in Figure~\ref{fig:overview}, two frozen low-level skills move the joints at 100\,Hz
(Section~\ref{sec:skills}), and a high-level controller sets the speed, the body height, and the jump trigger at
20\,Hz, either an RL policy (Section~\ref{sec:rl}) or a prompted language model (Section~\ref{sec:llm}).

\subsection{Part I: Low-level skills}
\label{sec:skills}

\begin{figure}[t]
\centering
\begin{minipage}[b]{0.49\linewidth}
\centering
\includegraphics[width=\linewidth]{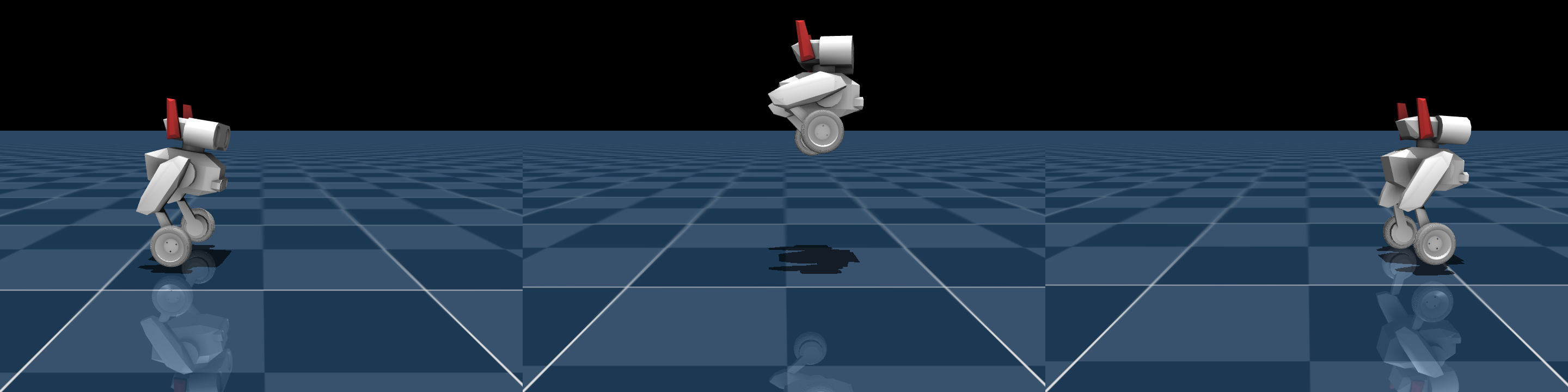}\\[-0.5mm]
{\small (a) $\pi_{\mathrm{jump}}$: stance, flight, landing.}
\end{minipage}\hfill
\begin{minipage}[b]{0.49\linewidth}
\centering
\includegraphics[width=\linewidth]{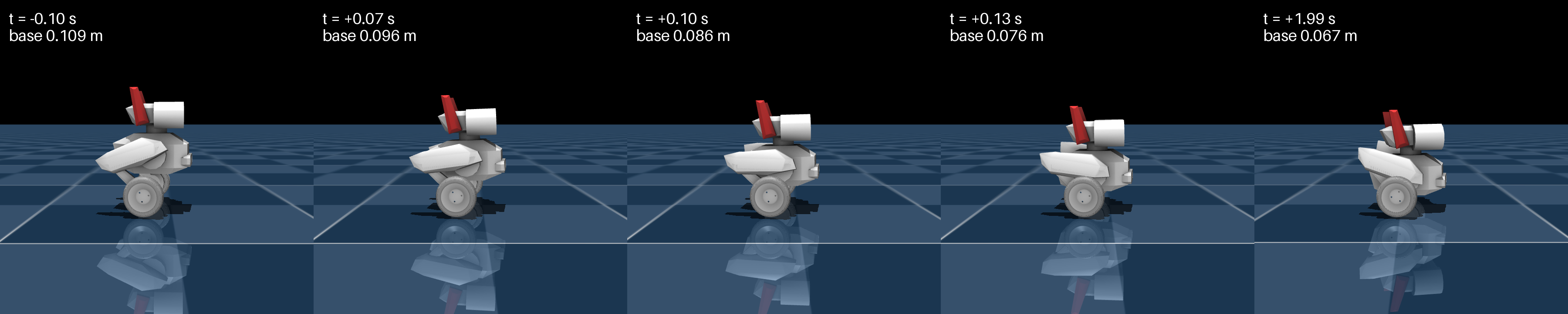}\\[-0.5mm]
{\small (b) $\pi_{\mathrm{crawl}}$: crouch from 0.109 to 0.067\,m.}
\end{minipage}
\caption{\textbf{The two frozen low-level skills} under scripted commands on flat ground.}
\label{fig:skills}
\end{figure}

\paragraph{Jump and Crawl Policies.}
Both skills are recurrent policies, a 512-unit GRU~\citep{cho2014gru} followed by an MLP, that map a
40-dimensional observation of body state and commands to targets for BENI's 7 joints at 100\,Hz. The jump policy
$\pi_{\mathrm{jump}}$ is the OpenBeni policy, used without modification: it tracks a speed command and jumps on a
trigger, raising the base from 0.11\,m to about 0.31\,m, and lands 95\% of 64 jumps on flat ground with a median
wheel clearance of 0.18\,m (Figure~\ref{fig:skills}a). Since height commands below the standing height barely move
its body, we obtain the crawl policy $\pi_{\mathrm{crawl}}$ by fine-tuning a copy of $\pi_{\mathrm{jump}}$ with PPO
for 5{,}000 updates on 4{,}096 parallel environments with base-height commands down to 0.067\,m.
$\pi_{\mathrm{crawl}}$ tracks base heights down to 0.067\,m within 4\,mm at 0--2\,m/s (18 of 18 tests) and lowers
the base from 0.109\,m to 0.076\,m in 0.13\,s (Figure~\ref{fig:skills}b), but fine-tuning erased the jump, whose
landing rate fell from 95\% to 25\%. Consequently, we keep both policies frozen and switch between them.

\paragraph{Skill Interface.}
A wrapper runs five control steps of $\Delta t=0.01$\,s per high-level step. By default, $\pi_{\mathrm{crawl}}$
tracks the commanded speed and height $(v_t,h_t)$. Since the OpenBeni jump command only accepts a request from a
settled standing stance, a trigger $j_t=1$ opens a latch of 0.6\,s, during which the wrapper commands the standing
height and zero yaw rate and issues the first jump request 0.2\,s after the trigger, repeating it until it is
accepted; $\pi_{\mathrm{jump}}$ then drives until shortly after touchdown. The fixed wait makes the take-off point
predictable: without it, a jump started 0 to 0.27\,s after its trigger, up to 0.24\,m apart at 1.2\,m/s, and the
robot crossed a 0.30\,m pit in only 7 to 12 of 32 runs; with it, 319 of 320 jumps started exactly 0.2\,s after their
trigger, and the robot crossed pits of 0.30 and 0.35\,m in 64 of 64 runs. Under a random policy, the jump command
accepts 16 of 173 triggers with a latch of 0.15\,s and 40 of 107 with 0.6\,s. Finally, a scripted heading hold
keeps the robot on the center line (Appendix~\ref{app:heading}), so that the high-level controller does not steer.

\subsection{Part II: RL controller}
\label{sec:rl}

The RL controller (Figure~\ref{fig:overview}) is a recurrent policy that maps the depth image and the body state to the commands $a_t=(v_t,h_t,j_t)$. It is trained first in env1, one obstacle at a time with a difficulty curriculum, and then in env2, on lanes of mixed obstacles, so that it learns to cross obstacle sequences.

\paragraph{Policy.}
We encode each depth image with a frozen DeFM encoder~\citep{patel2026defm}, a RegNetY-400MF pretrained on depth data, which maps the image, upsampled to $180\times240$, to a feature $z_t=E_{\phi}(d_t)\in\mathbb{R}^{440}$. A single
frame does not reveal an obstacle that has left the field of view, such as the slab of a tunnel above the robot, so the actor is recurrent: a 256-unit GRU~\citep{cho2014gru} and an MLP $(256,128)$ read $x_t=[\,p_t,\,g_t,\,z_t\,]\in\mathbb{R}^{464}$ and output the mean of a Gaussian policy $\pi_\theta(u_t\mid x_{1:t})$
over a raw action $u_t\in\mathbb{R}^{3}$, which is mapped to
\begin{equation}
v_t=\mathrm{clip}\big(0.8+0.4\,u_t^{(1)},\,0,\,1.5\big),\quad
h_t=\mathrm{clip}\big(h_{\mathrm{ref}}+0.02\,u_t^{(2)},\,0.067,\,h_{\mathrm{ref}}\big),\quad
j_t=\mathds{1}\big[u_t^{(3)}>1\big],
\label{eq:action}
\end{equation}
where $h_{\mathrm{ref}}=0.110$\,m is the standing height. The scales make a unit of exploration noise a meaningful
change of each command, and a zero action commands 0.8\,m/s at standing height without a jump, the stance from
which the jump command accepts a request.

\paragraph{Asymmetric Critic.}
The critic $V_\psi(s_{1:t})$, a 512-unit GRU and an MLP $(512,256,128)$, observes privileged
state~\citep{pinto2018asymmetric}: in place of the depth feature, the true base velocity, the height above
the ground, the lateral offset and heading in the lane, the kind, distance, and size of the next obstacle, the
number of obstacles left, and the fraction of the time budget that remains.

\paragraph{Reward.}
At every control step of $\Delta t=0.01$\,s, the policy receives
\begin{equation}
r_t = \Delta t\,\big(\dot{x}_t - c_t - 0.02\,\|\Delta u_t\|_2^2 - 0.1\big)
+ 2\,\big(\Phi_t-\Phi_{t-1}\big)
+ 10\,\mathds{1}^{\mathrm{succ}}_t - 5\,\mathds{1}^{\mathrm{fail}}_t
- \mathds{1}^{\mathrm{trig}}_t - 0.1\,\mathds{1}^{\mathrm{jump}}_t ,
\label{eq:reward}
\end{equation}
where $\dot{x}_t$ is the speed towards the goal, $c_t$ indicates body contact, $\Delta u_t$ is the change of the
speed and height actions, and the indicators mark a successful stop, a failure, an expired trigger, and a jump. The potential
$\Phi_t=\exp(-(g_t/0.3)^2)\exp(-(\nu_t/0.2)^2)$, with $\nu_t$ the planar speed, is close to one only when the robot
is stopped at the goal, so that its difference shapes the reward towards a stop without changing the optimal
policy~\citep{ng1999shaping}. A cost of $0.3$ per second for the lowest crouch away from a tunnel prevents the policy
from crouching permanently.

\paragraph{Optimization.}
We train with PPO~\citep{schulman2017ppo} in RSL-RL~\citep{schwarke2025rslrl} on 1280 parallel environments with
$\gamma=0.995$, an effective horizon of 200 high-level steps (10\,s), since the default $\gamma=0.99$ would look
only 5\,s ahead, whereas the success bonus arrives at the end of a lane (Appendix~\ref{app:train}).

\paragraph{env1: Single-Obstacle Curriculum.}
A policy placed directly on full-size obstacles rarely reaches the goal and therefore rarely observes the success
bonus. Motivated by terrain curricula~\citep{rudin2022learning}, env1 presents one obstacle per lane in a grid of
five obstacle kinds and five difficulty rows, where row 0 is a flat lane and rows 1 to 4 enlarge the obstacle up to
the largest size of Table~\ref{tab:obstacles} (Appendix~\ref{app:env}). Let $\ell_i\in\{0,\ldots,4\}$ denote the row
of environment $i$, and let $n_i^{+}$ count its consecutive successes and $n_i^{-}$ its consecutive failures that
end before the robot has passed the obstacle, both on the current row. After each episode,
\begin{equation}
\ell_i \leftarrow
\begin{cases}
\min\{\ell_i+1,\,4\}, & n_i^{+}\geq 5, \\[2pt]
\max\{\ell_i-1,\,0\}, & n_i^{-}\geq 2, \\[2pt]
\ell_i, & \text{otherwise},
\end{cases}
\label{eq:curriculum}
\end{equation}
and both counters are reset whenever the row changes. Unlike a global success-rate gate, the rule is applied per
environment, so a kind that is learned late does not hold back the others.

\paragraph{env2: Lanes of Mixed Obstacles.}
env2 places $K\sim\mathcal{U}\{4,5,6\}$ obstacles of random kind and size on a 37\,m lane, separated by gaps drawn from
$\mathcal{U}(2,4)$\,m. We generate five layouts of 16 lanes each; four layouts (64 lanes) are used for training,
whereas the fifth is the test layout, on which no training environment is ever placed. env2 uses no curriculum;
each episode moves the environment to a random training layout. Training starts from the env1 actor with a new
critic, since the env1 critic has never seen the goal distances and obstacle counts of env2
(Appendix~\ref{app:env}).
\subsection{Part III: LLM controller}
\label{sec:llm}

\begin{figure*}[t!]
    \centering
    \includegraphics[width=\linewidth]{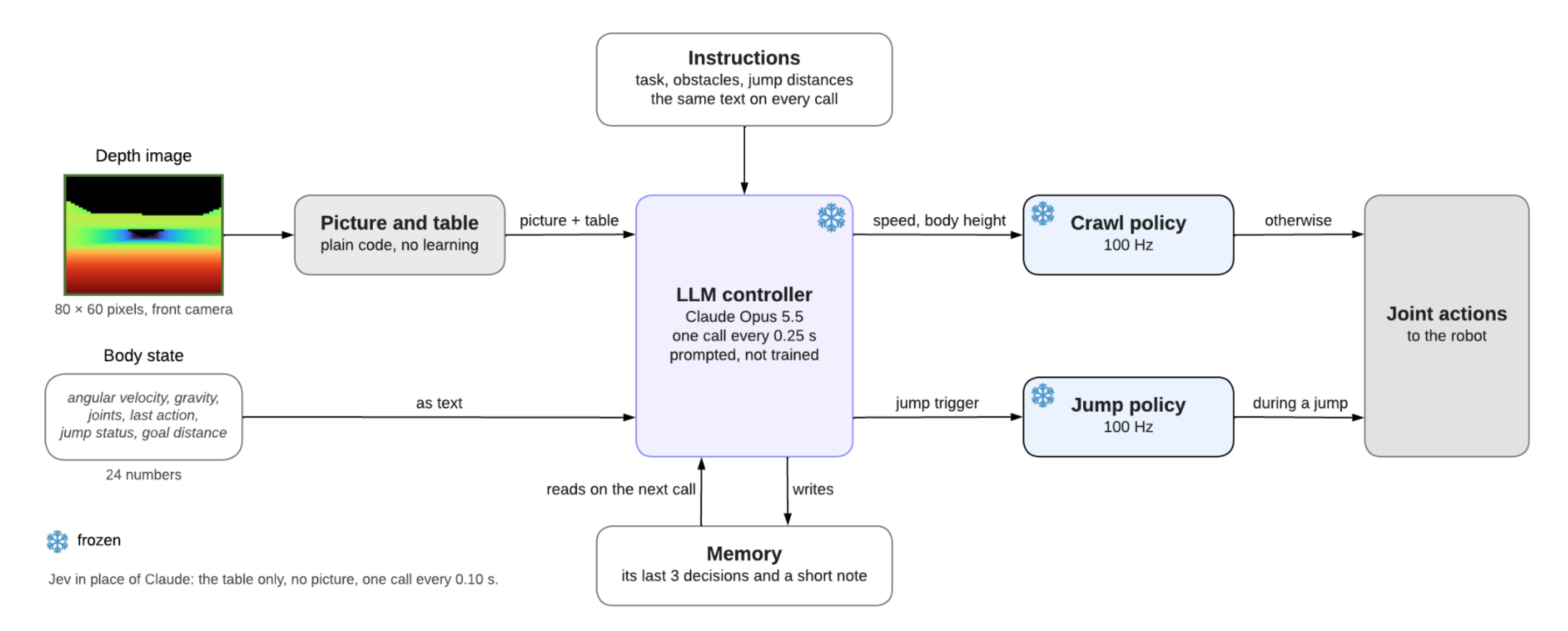}
    \caption{\textbf{Method overview with the LLM controller.} A prompted language model replaces the high-level
    policy of Figure~\ref{fig:overview}. The depth image is written as a picture and a table by fixed code, the
    body state is written as text, and the model keeps a short memory between calls. The two low-level policies
    are the same.}
    \label{fig:llm}
\end{figure*}

The LLM controller takes the RL policy's seat and nothing else is changed (Figure~\ref{fig:llm}). It receives the
same observation $o_t=(p_t,g_t,d_t)$ and returns the same three actions $a_t=(v_t,h_t,j_t)$ to the same skill
interface. It is not trained at all. What the RL policy learns via reward is simply fed to the language model in
the form of a fixed set of instructions.

\paragraph{Call Schedule.}
A language model does not answer within one high-level step of 0.05\,s. We therefore call it once every $n=5$
high-level steps, i.e., every 0.25\,s of simulated time, and pause the simulation until the answer comes back. A
call at step $t$ returns a plan $(v,h,m)$ for the next $n$ steps with the speed $v$ and height $h$ being held
constant for the duration of the plan and $m\in\{-1,0,\ldots,n-1\}$ specifying the step at which the jump is
triggered ($m=-1$ means no jump):
\begin{equation}
\begin{gathered}
  v_{t+i}=\mathrm{clip}(v,\,0,\,1.5),\qquad
  h_{t+i}=\mathrm{clip}(h,\,0.067,\,0.110),\\
  j_{t+i}=\mathds{1}[\,i=m\,],\qquad i=0,\ldots,n-1 .
\end{gathered}
\label{eq:plan}
\end{equation}
The step $m$ is what makes a slow controller actually useful for jumps. At 1.0\,m/s the robot will cover 0.25\,m
between calls whereas the scripted triggers on the pit lanes of env1 will only clear a pit of any width within a
window of 0.15\,m. With $m$ the model can place the trigger at 0.05\,m resolution.

\paragraph{Depth as a Picture and a Table.}
The RL policy reads the depth image via the DeFM encoder. For the language model the fixed code (with no learned
parameters) writes the same image $d_t$ in two forms. The first is the image itself: the $80\times60$ frame,
unsmoothed, enlarged and with the color corresponding to depth on a log scale from 0.1\,m to 6\,m. The second is a
table with one line per row of the image. Let $\bar d_r$ be the median depth of row $r\in\{0,\ldots,59\}$ over the
10 central columns, $f=30/\tan(86.5^\circ/2)=31.9$ pixels the focal length and $\tau_r=(r+\tfrac{1}{2}-30)/f$ the
tangent of the angle of row $r$ below the camera axis. With the body pitch $\beta_t=\mathrm{atan2}(-\hat g_x,-\hat
g_z)$ taken from the gravity direction $\hat g$ in $p_t$, the line for row $r$ contains:
\begin{equation}
  \epsilon_r=-\arctan\tau_r,\qquad
  s_r=\bar d_r\,(\cos\beta_t+\tau_r\sin\beta_t),\qquad
  \eta_r=\bar d_r\,(\sin\beta_t-\tau_r\cos\beta_t),
  \label{eq:table}
\end{equation}
i.e., the row elevation angle, the horizontal distance to the surface it is showing and the height of that surface
relative to the camera. The pitch correction maintains the table level as the body tilts so a flat floor will read
a constant height of approximately $-0.10$\,m at all distances. An obstacle then has a very simple signature: the
face of a box or a bar is a sequence of rows at the same distance but with increasing height; a pit is a jump in
the distance between two adjacent rows followed by rows below floor level; a tunnel slab is a return above the
camera with the floor running on underneath. Rows without a return are collapsed into a single line.
Equation~\ref{eq:table} is the pinhole unprojection of the central strip of $d_t$. It makes no use of any simulator
state and nothing beyond the observation $o_t$ that the RL policy is given. The proprioception $p_t$ and the goal
distance $g_t$ are expressed together as seven lines of text.

\paragraph{Instructions.}
Every call has the same instructions of about 1{,}200 words. They state the task and the failure conditions of the
problem formulation, the three commands and that the robot leaves the ground 0.2\,s after a trigger. For each of
the five obstacle types they specify the shape and what it requires: a jump which is triggered by a pit 0.38\,m or
a box 0.53\,m in front of the camera at 1.0\,m/s, or by a bar 0.62\,m in front at 1.2\,m/s; a crouch which is
completed 0.7\,m before a tunnel slab; and steady driving over a ramp. They also give a braking rule for the goal
($v=2\,(g_t-0.1)$\,m/s) and explain how to read the table. The distances are from scripted probes of the two skills
on the single-obstacle lanes of env1. There is no mention of any lane or any obstacle order.

\paragraph{Memory and Reply.}
The model has no state between calls, but the tunnel slab is out of view while the robot is still underneath it.
Each request therefore simply includes the last three decisions of the model and a note (at most 30 words) that the
model wrote to itself on the previous call. That text plays the role of the recurrent state of the RL policy and is
wiped clean at the start of every episode. The response is a JSON object with five fields: a one-sentence
description of the scene, the speed, the height, the jump step $m$ and the note.

\paragraph{Models.}
Our main LLM controller is Claude Opus~5.5. To measure how much the result depends on the model, we send identical
requests to Claude Sonnet~5.5 and Claude Haiku~5.5. We also evaluate Jev, a fast model that answers typed
multiple-choice questions and writes no text. Jev receives the instructions, the body state, and the table without
the picture, and answers five independent questions: the kind of the nearest obstacle, its distance, the speed,
stand or crouch, and jump now or not. Since it is asked whether to jump now and not on which step, it is called
every 0.10\,s.

\section{Experiments}

\subsection{Experimental Setup}

\paragraph{Evaluation Protocol.}
We first evaluate the RL controller on all 80 lanes of env2, i.e., the 64 training lanes and the 16 lanes of the
test layout (Figure~\ref{fig:lanes} in Appendix~\ref{app:env}), with 5 episodes per lane, a new random start and
goal in every episode, and deterministic actions. We compare two policies: the \emph{env1 policy}, the final policy
of the single-obstacle curriculum (iteration 3000), which has never seen a lane with more than one obstacle, and
the \emph{env2 policy}, obtained by continuing its training on the four training layouts (iteration 1000). The two
high-level controllers are then compared on the 16 test lanes (Section~\ref{sec:comparison}).

\subsection{Quantitative Results}

\paragraph{env1: The Curriculum Reaches the Hardest Row Early.}
The environments advance from rows 0 and 1 to the hardest row within the first 250 of the 3000 PPO iterations.
At the end of training, the running success rate on the hardest row lies between 92\% for the box and 100\% for the
ramp, so a single policy crosses each obstacle kind at its largest size when it appears alone.

\paragraph{env2: Training on Mixed Lanes Improves Both Seen and Unseen Lanes.}
Table~\ref{tab:rl} reports the episodes that reach the goal before and after the env2 training. The env1 policy, which has only seen single obstacles, already reaches the goal in 60\% of the episodes on the training layouts and in 61\% on the test layout, which indicates that the single-obstacle skills partly transfer to sequences. After the env2 training, the success rate rises to 78\% on the training layouts and to 68\% on the test layout. The gain on
the test layout is smaller than on the training layouts (6 against 18 percentage points), so part of the
improvement is specific to the 64 training lanes. We release iteration 1000, since iteration 3000 was no better on the
test layout (51 of 80 episodes against 54).

\begin{table}[ht]
\centering
\small
\begin{tabular}{l c c}
\toprule
Policy & Training layouts & Test layout \\
& (64 lanes $\times$ 5 episodes) & (16 lanes $\times$ 5 episodes) \\
\midrule
env1 policy, before any training on env2 & 60\% (191/320) & 61\% (49/80) \\
env2 policy, iteration 1000 (released) & \textbf{78\%} (249/320) & \textbf{68\%} (54/80) \\
\bottomrule
\end{tabular}
\caption{\textbf{Episodes that reach the goal on env2.} Every lane is run for 5 episodes with deterministic
actions, each with a new random start and goal; the counts are episodes.}
\label{tab:rl}
\end{table}
\subsection{Comparison with the LLM Controller}
\label{sec:comparison}

\paragraph{Protocol.}
We compare the controllers on the 16 test lanes with two episodes per lane, i.e., 32 episodes, separate from the 80 test episodes of Table~\ref{tab:rl}. To make the episodes
identical, we record the start position and the goal of every episode of an evaluation of the env2 policy and
place the robot and the goal at the same positions for the LLM controller. Each model is run once with the
instructions of Section~\ref{sec:llm}, which were fixed before the runs.

\begin{table}[t]
\centering
\small
\setlength{\tabcolsep}{3pt}
\begin{tabular}{l c c c c c}
\toprule
Controller & Goal reached & Obstacles passed & Calls per & Answer time per & Cost \\
& & / reached & episode & episode (s) & (USD) \\
\midrule
RL, env2 policy & 66\% (21/32) & \textbf{96\%} (151/157) & -- & -- & -- \\
LLM, Claude Opus 5.5 & \textbf{69\%} (22/32) & 93\% (143/153) & 79 & $237\pm68$ & 27.99 \\
LLM, Jev & 25\% (8/32) & 76\% (75/99) & 120 & $30\pm21$ & 0.58 \\
LLM, Claude Sonnet 5.5 & 13\% (4/32) & 69\% (63/91) & 44 & $115\pm67$ & 7.66 \\
LLM, Claude Haiku 5.5 & 6\% (2/32) & 55\% (37/67) & 37 & $98\pm89$ & 0.44 \\
\bottomrule
\end{tabular}
\caption{\textbf{The high-level controllers on the same 32 episodes} (16 test lanes $\times$ 2 episodes, identical
starts and goals). An obstacle counts as reached when the robot has passed all obstacles before it. The answer
time is the total time the model takes to answer in one episode (mean $\pm$ standard deviation), during which the
simulation is paused. Calls and cost are those of one run; a weaker model fails earlier and makes fewer calls.}
\label{tab:llm}
\end{table}

\paragraph{Results.}
As shown in Table~\ref{tab:llm}, the LLM controller with Claude Opus~5.5 reaches the goal in 22 of the 32 episodes and the RL controller in 21. The two controllers fail in different places. Five of the 11 failures of the RL controller occur after the last obstacle; in four of them, the robot comes to rest 0.3 to 0.4\,m before the goal, just outside the stop window of 0.3\,m, and is counted as stuck. During training, exploration noise of about 0.45\,m/s on the speed command likely nudges such a robot into the window, whereas the deterministic evaluation leaves it at rest. In contrast, all 10 failures of the LLM controller occur at an obstacle that requires a jump (Table~\ref{tab:kinds} in Appendix~\ref{app:kinds}). With identical requests, Claude Sonnet~5.5 and Claude Haiku~5.5 reach the goal in only 4 and 2 episodes, and Jev, with its reduced request, in 8, so the controller works only with the strongest model, and only because the simulation waits about 3\,s for each of its answers.

\subsection{Qualitative Results}

Figure~\ref{fig:teaser} shows the RL controller (env2 policy) on a test lane: it triggers the jump before the pit,
lowers the body before the tunnel and raises it again behind the slab, and jumps the bar, i.e., it selects the skill
for each obstacle from the depth image and switches between the skills within one episode. We also release a web
page that runs the env2 policy, in which a visitor builds a lane of 4 to 6 obstacles and watches BENI cross
it.\footnote{\url{https://huggingface.co/spaces/XueruiWang/beni-parkour}} The browser port reaches the goal in 75\%
of 400 env2 episodes, against 76\% in Python. Code and videos are available at
\url{https://github.com/Xuerui-Wang-oss/BENI_PARKOUR}.

\section{Limitations}

All results come from simulation with noise-free depth and no domain randomization, on straight lanes with
full-width obstacles, a scripted heading hold, and a known goal distance. Both controllers are bounded by the frozen
skills, each RL stage was trained once with a single seed on 64 fixed lanes, and each language model was run once, with jump distances from env1 in its instructions.

\section{Conclusion and Future Work}

We study depth-based parkour for BENI with two frozen skills and two high-level controllers. The RL controller, trained through a per-environment curriculum and then on mixed lanes, reaches the goal in 78\% of the episodes on its training lanes and in 68\% on held-out lanes. On the same 32 held-out episodes, the untrained LLM controller (Claude Opus~5.5) reaches the goal about as often (22 against 21). The two controllers trade training cost against inference cost. The RL controller needs about 14 hours of training but then runs in real time at no cost per episode, whereas the LLM controller needs no training but works only with the strongest model, which runs about 12 times slower than real time and costs about \$0.87/episode. Future work could regenerate the lanes per episode, distill the language model into a fast policy, and move both to the real robot.

\clearpage

\bibliography{references} %

\clearpage
\appendix
\raggedbottom

\section{Training Environments}
\label{app:env}

\begin{figure}[H]
\centering
\includegraphics[width=0.42\linewidth]{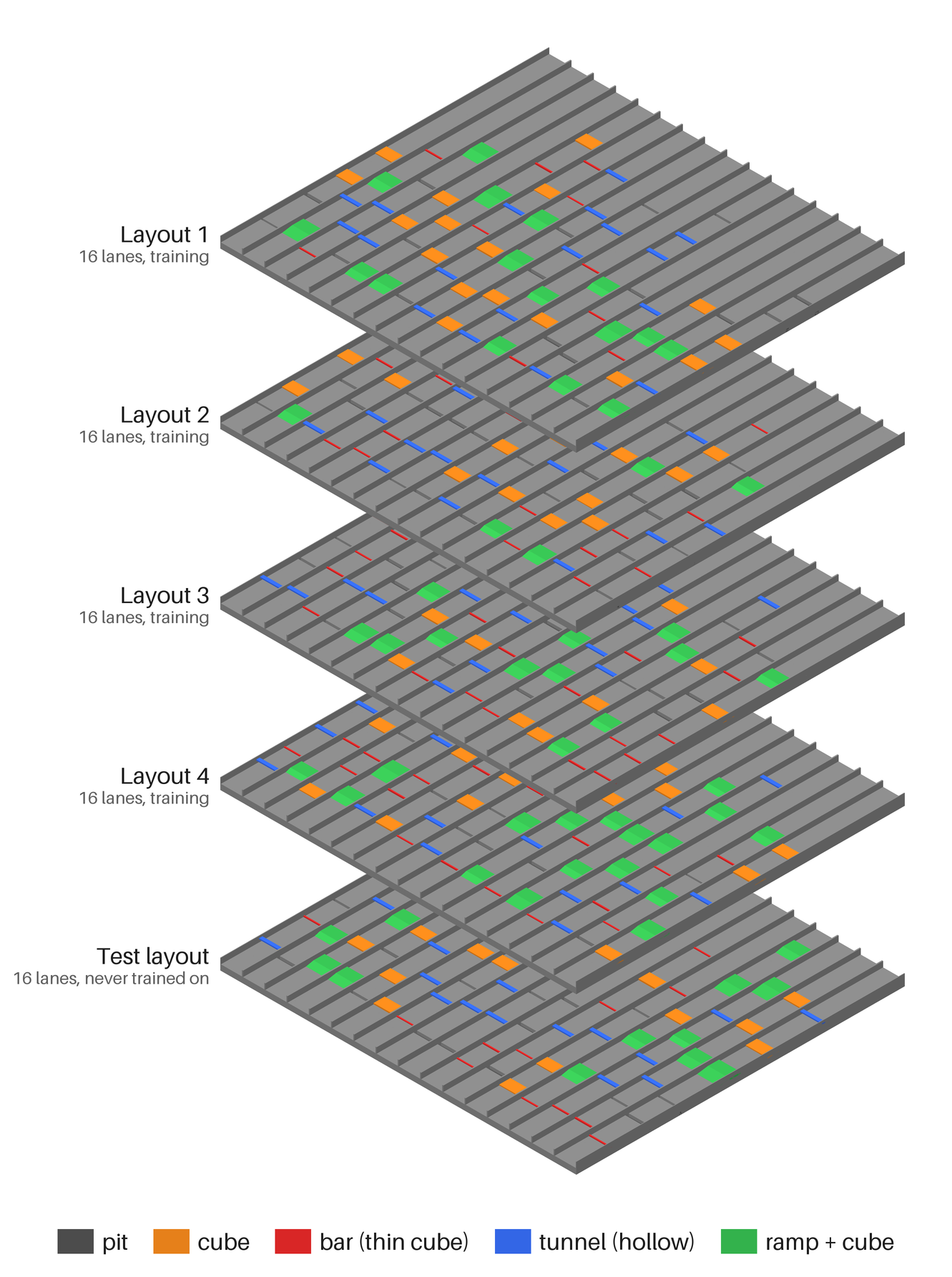}
\caption{\textbf{The five layouts of env2.} Each layout has 16 lanes with 4 to 6 obstacles of random kind and
size. Layouts 1 to 4 are used for training, and the test layout is never trained on. The cube in the legend is
the box of Table~\ref{tab:obstacles}.}
\label{fig:env2}
\end{figure}

\begin{figure}[H]
\centering
\includegraphics[width=0.85\linewidth]{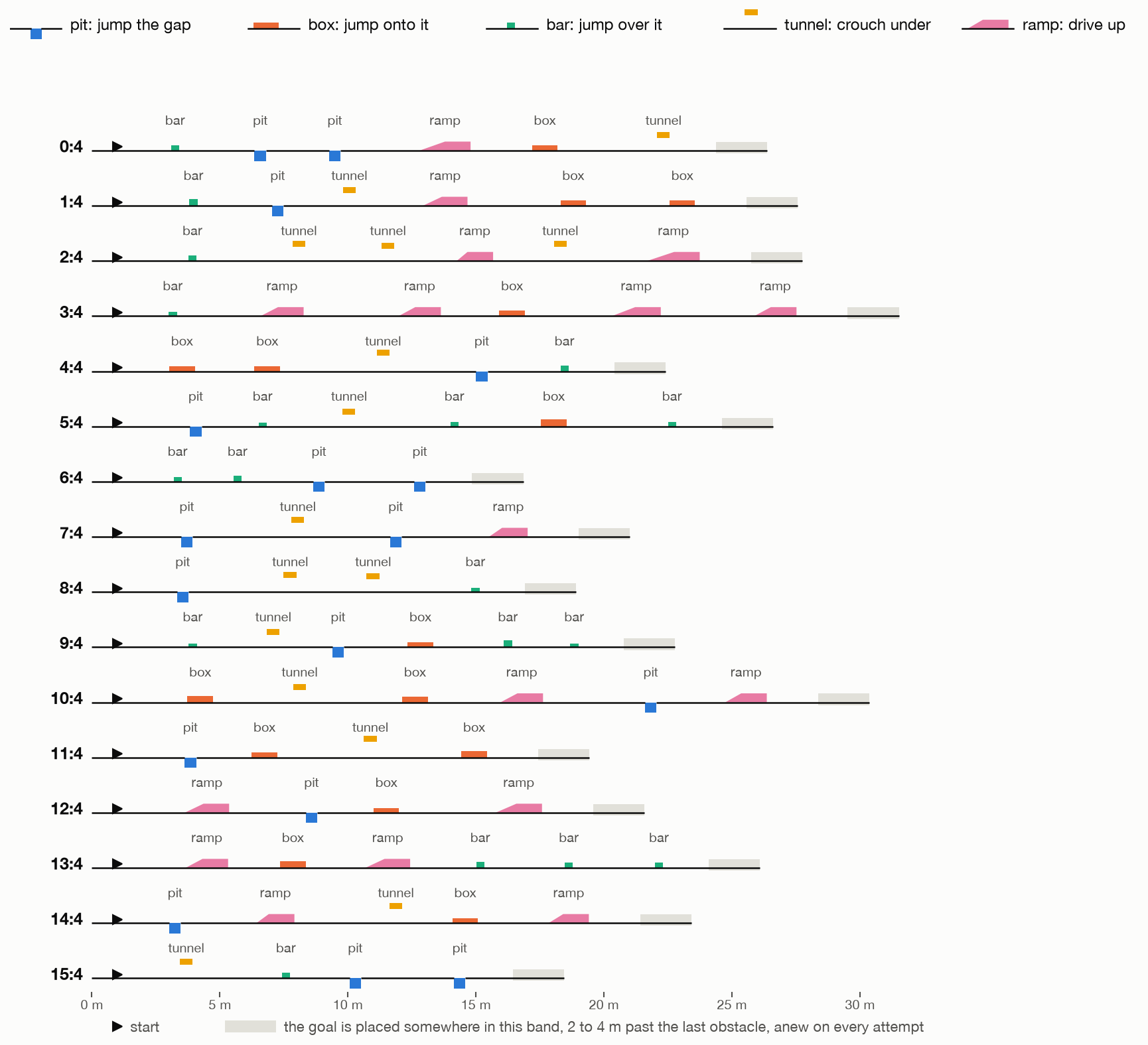}
\caption{\textbf{The 16 test lanes, seen from the side.} A label $c{:}4$ denotes lane $c$ of the test layout,
which is layout row 4 of env2. The robot drives from left to right; heights are stretched and short obstacles
widened for visibility.}
\label{fig:lanes}
\end{figure}

Table~\ref{tab:env} lists the settings of both training environments, Figure~\ref{fig:env2} shows the five layouts
of env2, and Figure~\ref{fig:lanes} shows the 16 lanes of the test layout.

\paragraph{env1.}
Each lane is 12\,m long, and every episode draws a new start position and a new goal 2 to 4\,m past the obstacle,
so that the policy cannot rely on a fixed distance to the obstacle. The grid of five kinds and five rows holds 256
environments per kind. All environments start on rows 0 and 1, and env1 is trained for 3000 PPO iterations.

\paragraph{env2: Layout Sampling.}
Each obstacle is drawn uniformly from the five kinds, and its size is drawn uniformly from the whole range of env1.
env2 uses no curriculum, since the sizes are random from the first episode. Whenever an episode ends, the
environment moves to one of the four training layouts chosen uniformly at random. Consequently, about a quarter of
the environments is on each layout at any time, and every PPO update contains experience from all 64 training lanes.

\paragraph{env2: Warm Start.}
Training starts from the env1 actor, whereas the critic is initialized anew. The env1 critic is not reused because
its inputs leave the range it was trained on: in env2 the number of obstacles left reaches 6 (0 or 1 in env1) and
the distance to the goal reaches 30\,m, which lie 11 to 12 standard deviations outside the statistics of its input
normalizer. To prevent an untrained critic from degrading the pretrained actor, only the critic is updated during
the first 50 iterations. The actor is then released with a learning rate of $10^{-4}$, from which the adaptive
schedule takes over. env2 is trained for 3000 iterations, which takes about 10 hours at 12\,s per iteration.

\begin{table}[H]
\centering
\small
\begin{tabular}{l l l}
\toprule
& env1 & env2 \\
\midrule
Lane (length $\times$ width) & 12\,m $\times$ 2\,m & 37\,m $\times$ 2\,m \\
Obstacles per lane & 1 (row 0: none) & 4 to 6, random kinds \\
Lanes & 5 kinds $\times$ 5 rows & (4 training + 1 test layouts) $\times$ 16 \\
Pit width (m) & 0.15, 0.25, 0.30, 0.35 & $\mathcal{U}(0.15,0.35)$ \\
Box and bar height (m) & 0.06, 0.08, 0.10, 0.12 & $\mathcal{U}(0.06,0.12)$ \\
Tunnel clearance (m) & 0.26, 0.23, 0.21, 0.20 & $\mathcal{U}(0.20,0.26)$ \\
Ramp slope & 8$^\circ$, 12$^\circ$, 16$^\circ$, 20$^\circ$ & $\mathcal{U}(8^\circ,20^\circ)$ \\
Gap between obstacles & -- & $\mathcal{U}(2,4)$\,m \\
Start to first obstacle & 1.5 to 3.5\,m (row 0: goal 3 to 6\,m ahead) & 1.5 to 3.5\,m \\
Goal & 2 to 4\,m past the obstacle & 2 to 4\,m past the last obstacle \\
Environments & 256 per kind, starting on row 0 or 1 & a random training layout per episode \\
Promotion (Eq.~\ref{eq:curriculum}) & after 5 successes in a row on the row & -- \\
Demotion (Eq.~\ref{eq:curriculum}) & after 2 failures in a row before the obstacle & -- \\
Initialization & from scratch & env1 actor, new critic \\
PPO iterations & 3000 & 3000 (iteration 1000 released) \\
\bottomrule
\end{tabular}
\caption{\textbf{The two training environments.} For env1 the four values of each obstacle are those of rows 1 to
4. Both environments use 1280 parallel robots.}
\label{tab:env}
\end{table}

\clearpage

\section{RL Training Details}
\label{app:train}

Table~\ref{tab:ppo} lists the PPO settings shared by env1 and env2. The action standard deviation is initialized to 1.0
for all three action dimensions, which is why the action mapping of Equation~\ref{eq:action} scales each dimension
so that a unit of noise is a sensible exploration width for all three.

\begin{table}[H]
\centering
\small
\begin{tabular}{l l}
\toprule
Setting & Value \\
\midrule
Parallel environments & 1280 \\
Rollout length & 24 high-level steps (1.2\,s) \\
Discount $\gamma$, GAE $\lambda$ & 0.995, 0.95 \\
Clipping range & 0.2 \\
Entropy coefficient & 0.001 \\
Learning rate & $10^{-3}$, adaptive to a target KL of 0.01 \\
Epochs, minibatches per iteration & 5, 4 \\
Value loss coefficient, max.\ gradient norm & 1.0, 1.0 \\
Initial action std & 1.0 for each of the three dimensions \\
Actor & GRU 256, MLP $(256,128)$, input 464 \\
Critic & GRU 512, MLP $(512,256,128)$, privileged input \\
env2 only & 50 critic-only iterations, then actor learning rate $10^{-4}$ \\
\bottomrule
\end{tabular}
\caption{\textbf{PPO settings of the RL controller.}}
\label{tab:ppo}
\end{table}

\begin{figure}[H]
\centering
\includegraphics[width=\linewidth]{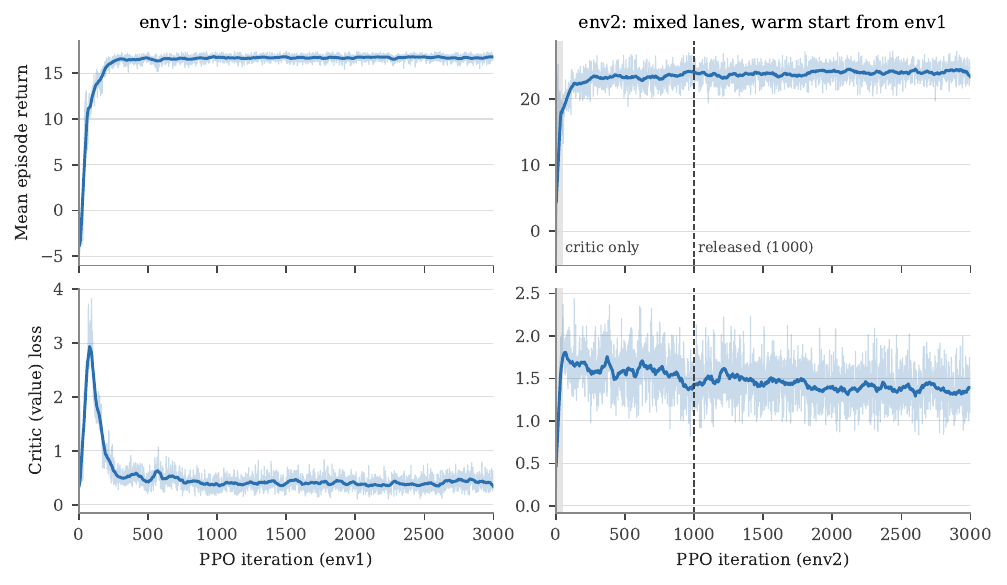}
\caption{\textbf{Training curves of the RL controller.} Mean return of the last 100 finished episodes (top) and
critic loss (bottom) at every PPO iteration of env1 (left) and env2 (right). Light lines are raw values, and dark
lines a moving average over 50 iterations. In env2, the shaded band marks the 50 critic-only iterations, and the
dashed line the released iteration 1000.}
\label{fig:curves}
\end{figure}

\paragraph{Training Curves.}
Figure~\ref{fig:curves} shows the mean episode return and the critic loss of both training stages. In env1, the
return rises from about $-4$ to about 16 within the first 250 iterations, the period in which the curriculum moves
the environments to the hardest row, and remains there until iteration 3000. The critic loss peaks at about 3 while
the return changes fastest and then settles near 0.4. In env2, the return already rises during the first 50
iterations, although the actor is frozen, since the first episodes to end are the short, failed ones. It then
levels off at 23 to 24, and iterations 1000 and 3000 reach a similar return, which agrees with
Table~\ref{tab:rl}. The critic loss stays between 1.4 and 1.6, higher than in env1, which we attribute to the env2
episodes, which are about 2.6 times longer and collect larger returns.

\begin{figure}[H]
\centering
\includegraphics[width=\linewidth]{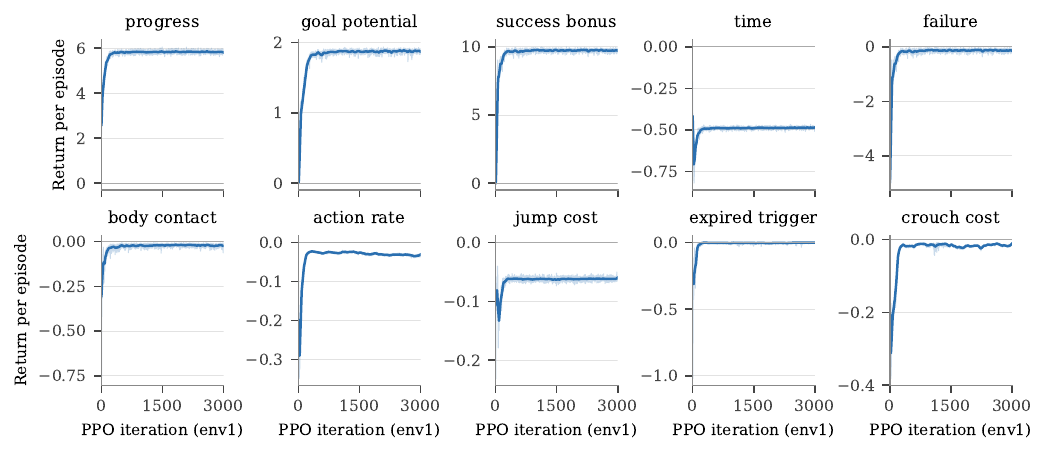}
\caption{\textbf{The env1 return split by reward term} (Equation~\ref{eq:reward}), each shown as its mean sum per
finished episode. Light lines are raw values, and dark lines a moving average over 50 iterations. The ten terms add
up to the return of Figure~\ref{fig:curves}.}
\label{fig:terms}
\end{figure}

\paragraph{Reward Terms in env1.}
Figure~\ref{fig:terms} splits the env1 return into the terms of Equation~\ref{eq:reward}. In the first iterations,
every episode ends in a failure ($-5$) and none collects the success bonus. Within the first 250 iterations, the
success bonus approaches its maximum of 10, the goal potential approaches its maximum of 2, and the failure term
shrinks to about $-0.2$. Most of the remaining return comes from progress (about 5.8 per episode), whereas the
penalties for body contact, action rate, jumps, expired triggers, and crouching stay below 0.07 each, and the time
cost settles at about $-0.5$. Consequently, the return is dominated by the success bonus and the progress term, and
no penalty outweighs them.

\begin{figure}[H]
\centering
\includegraphics[width=\linewidth]{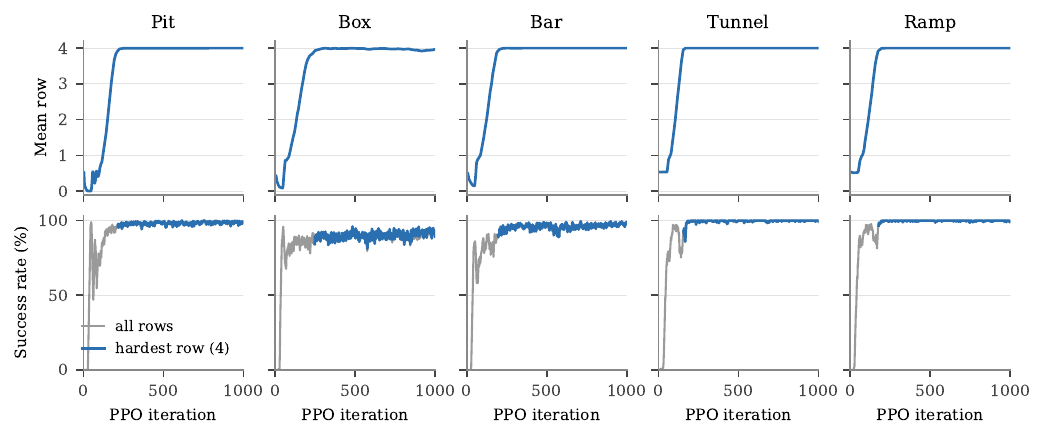}
\caption{\textbf{The env1 curriculum per obstacle kind.} Top: mean row of the 256 environments of each kind (row 0
is a flat lane, row 4 the largest obstacle). Bottom: running success rate of the episodes of each kind on all rows
(gray) and on the hardest row (blue), an exponential average over about the last 100 episodes; the hardest-row
curve starts once the mean row of the kind exceeds 3.9. Only the first 1000 of the 3000 iterations are shown, since
the curves change little afterwards.}
\label{fig:curriculum}
\end{figure}

\paragraph{Curriculum per Obstacle Kind.}
Figure~\ref{fig:curriculum} shows how each obstacle kind moves through the curriculum of
Equation~\ref{eq:curriculum}. The three kinds that require a jump first drop to the flat row (a mean row below 0.2
at iteration 50), since a policy that does not jump yet fails them, whereas the tunnel and the ramp stay on their
starting rows. The tunnel and the ramp then reach the hardest row first, after 153 and 173 iterations, followed by
the bar (191), the pit (211), and the box (243). After iteration 1200, the hardest-row success rate stays between
92\% and 100\% for the pit, the bar, the tunnel, and the ramp, but varies between 80\% and 97\% for the box, which
remains the hardest kind.

\clearpage

\section{Per-Kind Results of the Comparison}
\label{app:kinds}

\begin{table}[H]
\centering
\small
\begin{tabular}{l c c c c c}
\toprule
& Pit & Box & Bar & Tunnel & Ramp \\
\midrule
RL, env2 policy & 28/31 & 27/29 & 34/35 & 29/29 & 33/33 \\
LLM, Claude Opus 5.5 & 29/33 & 27/30 & 28/31 & 28/28 & 31/31 \\
LLM, Jev & 16/24 & 8/14 & 15/22 & 20/21 & 16/18 \\
LLM, Claude Sonnet 5.5 & 15/22 & 8/14 & 14/19 & 11/21 & 15/15 \\
LLM, Claude Haiku 5.5 & 6/18 & 4/12 & 10/18 & 5/7 & 12/12 \\
\bottomrule
\end{tabular}
\caption{\textbf{Obstacles passed of those reached, per kind,} in the 32 episodes of Table~\ref{tab:llm}.}
\label{tab:kinds}
\end{table}
Table~\ref{tab:kinds} splits the obstacles of Table~\ref{tab:llm} by kind. The RL controller and the LLM controller with Claude Opus~5.5 pass every tunnel and every ramp that they reach, and both fail only at the three kinds that require a jump; the biggest difference between them is at the bar (34 of 35 against 28 of 31). The smaller models already fail at obstacles that need no jump timing: Claude Sonnet~5.5 passes only 11 of 21 tunnels, and Claude Haiku~5.5 only 5 of 7. The number of obstacles reached differs between the controllers because an episode ends at its first failure, so a controller that fails early never gets to the obstacles that come after that point.

\section{Heading Hold}
\label{app:heading}

Let $\psi_t$ denote the heading of the robot relative to the lane direction and $y_t$ its lateral offset from the
center line. A scripted controller commands the yaw rate
\begin{equation}
\omega_t=\mathrm{clip}\big(2\,(\psi_t^{\ast}-\psi_t),\,-1,\,1\big),\qquad
\psi_t^{\ast}=\mathrm{clip}\big(-0.5\,y_t,\,-0.2,\,0.2\big),
\label{eq:heading}
\end{equation}
where $\psi_t^{\ast}$ is a target heading (rad) that points back towards the center line and $\omega_t$ is given in
rad/s. Without the heading term, robots reached a lane wall in 13 of 52 trials; without the lateral term, each
landing left the robot 0.14 to 0.43\,m further off the center line.

\end{document}